\documentclass{article}

\usepackage{PRIMEarxiv}

\usepackage{algorithm}
\usepackage{algpseudocode}
\usepackage{amsmath,amssymb}

\usepackage{booktabs}
\usepackage{graphicx}
\usepackage{array}
\usepackage{placeins}
\usepackage{tikz}
\usetikzlibrary{arrows.meta,positioning}

\usepackage[utf8]{inputenc} % allow utf-8 input
\usepackage[T1]{fontenc}    % use 8-bit T1 fonts
\usepackage{hyperref}       % hyperlinks
\usepackage{url}            % simple URL typesetting
\usepackage{booktabs}       % professional-quality tables
\usepackage{amsfonts}       % blackboard math symbols
\usepackage{nicefrac}       % compact symbols for 1/2, etc.
\usepackage{microtype}      % microtypography
\usepackage{lipsum}
\usepackage{natbib}
\usepackage{fancyhdr}       % header
\usepackage{graphicx}       % graphics
\graphicspath{{media/}}     % organize your images and other figures under media/ folder

\title{GAPMem: Boundary-First Graph-Constrained Preference Memory Formation for Personalized LLM Agents}
\author{Tao Yu\thanks{Corresponding author: Tao Yu, Redbear. Email: \href{mailto:yutao@redbearai.com}{\texttt{yutao@redbearai.com}}.}, Deliang Wen, Ke Sun, Yu Wang}

\begin{document}
\maketitle

\begin{abstract}
Personalization is a central goal of memory-augmented large language model (LLM) agents, but effective personalization requires more than retaining information about a user. An agent must also determine which preferences are stable enough to remember, what evidence supports them, and the contexts in which they should apply. Without these controls, explicit requests may be confused with inferred tendencies, preferences may be generalized beyond their intended scope, and memories from one scenario may influence responses in another. This paper introduces GAPMem (Boundary-First Graph-Constrained Preference Memory Formation), a framework that treats preference boundaries as a first-class component of memory formation and retrieval. GAPMem distinguishes explicit preferences extracted from dialogue from implicit preferences consolidated from existing memories, and represents preference evidence and contextual scope through graph-constrained relations. By identifying a preference’s applicability before activating it, the framework aims to support context-sensitive personalization while limiting unsupported generalization and cross-scenario interference. We report an exploratory preference-retrieval study on three CUPID cases, comparing a full-history Base LLM with raw-memory retrieval, raw memory combined with scenario-aware retrieval, evidence-based preference retrieval, and scenario-aware preference retrieval. The evaluation examines precision, recall, F1, strict checklist coverage, contradictions, and retrieval from irrelevant scenarios. Across the evaluated cases, scenario-aware retrieval achieved an F1 of 0.8235, evidence-based retrieval achieved strict checklist coverage of 1.0000, and combining raw memory with scenario-aware retrieval improved F1 over raw memory alone from 0.3333 to 0.4667. The results describe retrieval behavior in these cases; they do not independently validate graph constraints, boundary-first admission, or end-to-end personalization. The small case set, model-based judgments, and limited reproducibility restrict the conclusions to this exploratory study.
\end{abstract}


\section{Introduction}
\label{sec:introduction}

Large language model (LLM) agents increasingly rely on long-term memory to maintain continuity across interactions and personalize responses to individual users \cite{park2023generative,packer2023memgpt,zhong2024memorybank}. Among the information that such memory may retain, user preferences are particularly consequential: they guide choices about content, style, level of detail, and task execution, allowing an agent to adapt beyond the immediate prompt. Yet forming a useful preference memory requires more than recording what a user said or did. A preference may be explicitly stated as a durable instruction, expressed as a one-time task request, or implicitly revealed through choices, repeated requests, and corrections. Even when a preference is identified correctly, its applicability may remain uncertain: it may be local to the observed task, generalize to a broader class of situations, or coexist with a different preference elsewhere. Thus, preference memory must represent not only what a user prefers, but also the evidence and conditions that support applying that preference.

Recent work exposes several connected challenges in this process. Preference benchmarks distinguish explicit statements from implicit signals, but systems must still separate durable preferences from task-specific instructions and determine whether behavioral evidence is sufficient to support a reusable preference. PrefEval evaluates explicit and implicit preference inference and following in long conversational histories \cite{zhao2025prefeval}, whereas CUPID focuses on preferences revealed through multi-turn feedback and the selection of contextually relevant prior interactions \cite{kim2025cupid}. These benchmarks demonstrate difficulties in inference and contextual application, but they evaluate model performance rather than prescribe an evidence-grounded policy for admitting preferences into persistent memory. In memory organization, CreaMem partitions general user memories into three Life, Work, and Interest scene memories and represents experience from episodic and trait perspectives \cite{sun2026creamem}; this scene-aware design motivates reducing cross-context interference, but does not specify the evidence-supported applicability conditions of each atomic preference. We therefore extend the scene-level intuition into a four-aspect descriptor—scenario, topic, object, and goal—for describing where a preference was observed. Dynamic linking in A-Mem motivates representing relations among memories \cite{xu2025amem}, while PAMU motivates tracking preference changes over time \cite{sun2026pamu}; neither relational organization nor preference updating alone resolves whether a preference's scope is justified by its evidence. The central problem addressed here is consequently how to form preference memories that preserve provenance, context, applicability boundaries, exceptions, and update status, without converting uncertain scope into a global default.

\begin{figure}
  \centering
  \includegraphics[width=\linewidth]{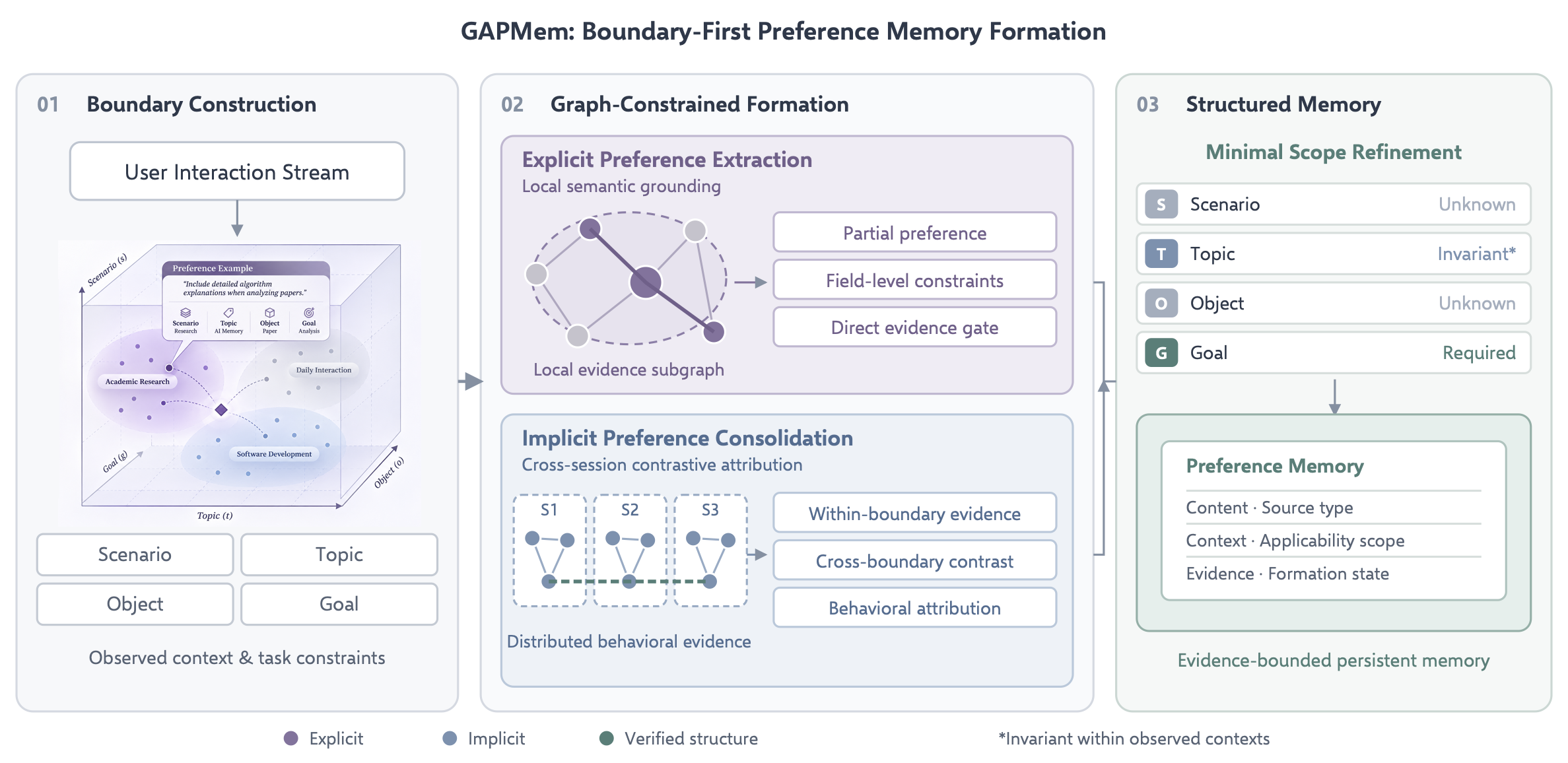}
  \caption{Overview of GAPMem. The formation pipeline follows the order described in Section~\ref{sec:method}: dual-source preference inference and evidence judgment, four-field contextualization, and boundary assessment before stable graph writing. At request time, boundary constraints filter retrieved candidates before ranking. Observed context records where evidence appeared; it does not by itself establish where a preference applies.}
  \label{fig:fig1}
\end{figure}

We propose \textsc{GAPMem} (\emph{Boundary-First Graph-Constrained Preference Memory Formation for Personalized LLM Agents}), a preference-memory formation framework that establishes evidence-supported boundaries before admitting candidate preferences into persistent memory. GAPMem uses differentiated paths for explicit and implicit preference formation. The explicit path extracts candidates from user-authored statements and corrections, distinguishing reusable preferences from instructions limited to the current task. The implicit path derives candidate preferences from user-attributable choices, repeated requests, and edits in native memory; an independent evidence check assesses whether the cited evidence supports the preference and whether it is reusable. Each preference is represented as an atomic claim linked to its source evidence, observed context, applicability boundary, and memory state. The context descriptor is represented by four open-valued aspects—scenario, topic, object, and goal (STOG)—whereas the boundary records supported applicability conditions and exceptions. A typed graph links these elements through relations such as \emph{supported by}, \emph{observed in}, \emph{applies under}, \emph{excluded under}, \emph{contradicts}, and \emph{supersedes}. When evidence does not establish whether a preference is local or general, GAPMem preserves its scope as unknown; preferences supported in distinct contexts may coexist, and a durable update requires evidence that supports revision. The present study describes this design and examines preference retrieval on three CUPID cases. Whether boundary-first admission and graph constraints improve formation reliability, prevent unsupported generalization, or improve final response alignment remains to be tested independently.

The paper makes three contributions:
\begin{itemize}
    \item We formulate preference memory formation as an evidence-grounded boundary decision, distinguishing observed context from supported applicability scope.
    \item We introduce a graph-constrained representation and differentiated formation pipeline that link explicit and implicit preference candidates to their evidence, context, boundaries, exceptions, and update states.
    \item We report an exploratory preference-retrieval study on three CUPID cases, separating retrieval metrics from checklist diagnostics and identifying the formation and response-level questions that remain untested.
\end{itemize}

\section{Related Work}

\subsection{Preference Inference and Consolidation from Explicit and Implicit Signals}

Long-term personalized agents must infer user preferences from interaction histories rather than rely solely on preferences stated as explicit instructions. General-purpose memory systems provide the basic operations for this process: Generative Agents maintain a stream of experiences and derive higher-level reflections for later use; MemGPT manages information across limited and persistent memory tiers; and MemoryBank combines memory retrieval with mechanisms for retaining user-related information over time \cite{park2023generative,packer2023memgpt,zhong2024memorybank}. More recent agentic memory work, such as A-Mem, dynamically links and reorganizes memory entries as new interactions arrive \cite{xu2025amem}. These systems establish that persistent memory requires selection, abstraction, retrieval, and revision. However, their central object is generally broad interaction or event memory; they do not by themselves specify how an agent should distinguish a directly stated preference from a preference inferred from repeated choices, corrections, or other behavioral evidence.

Preference-focused benchmarks make this distinction more explicit. PrefEval evaluates preference recognition and following across long-context, multi-session conversations, including both explicit statements and implicit signals such as choices \cite{zhao2025prefeval}. CUPID studies preferences that emerge through contextual interaction and multi-turn feedback, showing why a preference cannot always be read from a single isolated utterance \cite{kim2025cupid}. RealPref extends evaluation to long-horizon interactions and multiple levels of preference expression, from explicit to implicit \cite{guo2026realpref}. Work on latent preference discovery likewise asks whether models can infer information that users have not stated verbatim \cite{tsaknakis2026latent}. Together, these studies motivate treating explicit and implicit preference evidence as distinct sources of inference. Their primary contribution, however, is evaluation of inference or preference following; they do not define a persistent memory formation process that records the evidence for each inferred preference and controls how that preference is consolidated.

Research on preference updating begins to address this formation problem. PAMU combines short-window and long-term signals to refine preference representations as user behavior changes \cite{sun2026pamu}. PRefine models latent preferences as hypotheses that can be generated, checked, and revised over interaction histories \cite{yoon2026mpt}. These approaches highlight two useful ideas for preference memory: a preference should be revisable, and recent evidence should be considered alongside longer-term patterns. Yet temporal aggregation or hypothesis refinement alone does not determine whether an observed behavior is actually attributable to a stable user preference, nor whether that preference should be retained beyond the interaction in which it appeared. GAPMem therefore treats explicit statements and implicit behavioral evidence as separate inference routes and makes evidence support part of preference consolidation, rather than treating every recurring or recent signal as an equally established memory.

\subsection{Contextualization of Preference Memory}

A user may prefer different response styles, tools, or levels of detail across tasks and social situations. Contextual preference benchmarks demonstrate that personalization cannot be reduced to retrieving a single global user profile. CUPID evaluates whether systems can infer preferences associated with the context of an interaction, while PrefEval and RealPref test whether preferences expressed across sessions continue to guide responses when relevant \cite{kim2025cupid,zhao2025prefeval,guo2026realpref}. This line of work establishes the importance of contextual preference recognition, but evaluation of context-sensitive answers does not necessarily provide a memory representation that distinguishes the context in which a preference was observed from the conditions under which it should apply.

Scene-aware memory architectures offer a related organizational principle. CreaMem partitions general memories into Life, Work, and Interest scene stores, and uses episodic and trait-based representations to reduce cross-scene interference during retrieval \cite{sun2026creamem}. This motivates separating memories by scene rather than placing all personal information into one undifferentiated retrieval space. However, CreaMem's three scene stores are an architecture for organizing general memories; they are not a four-field schema for preference scope. GAPMem adapts the scene-separation idea to preference memory by representing context through four descriptors---scenario, topic, object, and goal---so that the system can describe where a preference was observed and what it concerns. These descriptors are a GAPMem design choice, not categories claimed by CreaMem.

Contextualization also concerns how a preference changes across time and related situations. PAMU's combination of short-term and long-term signals provides a mechanism for representing both local variation and persistent tendencies, while A-Mem illustrates how links between memories can be updated as new information arrives \cite{sun2026pamu,xu2025amem}. These ideas are useful for handling evolving or related preference evidence, but they do not make context itself an applicability condition. In GAPMem, contextual descriptors are therefore kept distinct from preference scope: the fact that a preference was observed in one scenario is evidence about its origin, but does not automatically prove that it applies globally or to every similar scenario.

\subsection{Boundary Control for Preference Memory}

A central difficulty in preference memory is preventing a locally valid preference from being generalized to unrelated situations. Recent evaluation work identifies this as a failure of selective application. BenchPreS measures whether persistent user preferences are appropriately applied or suppressed across communication contexts, and finds that stronger preference adherence can co-occur with over-application \cite{yoon2026benchpres}. OP-Bench similarly evaluates over-personalization, including irrelevant use, repetition, and sycophantic use of stored personal information \cite{hu2026opbench}. These benchmarks show that successful retrieval and personalization are not sufficient: an agent also needs to decide when a remembered preference should remain inactive. They primarily evaluate the use of already stored memories, however, and do not fully specify how applicability boundaries should be established when the preference is first inferred and written.

Several systems address selective memory writing. AdaMem learns context-conditioned memory policies that guide what an agent writes, and shows that explicit feedback can improve selective writing while policy execution remains difficult \cite{chen2026adamem}. This is closely related to the question of whether a candidate preference should be admitted into persistent memory. A different but particularly close line of work is HabitusMem, which represents preference beliefs as records containing a claim, evidence, scope, and status, and uses them for updating and request-time projection \cite{lu2026habitusmem}. HabitusMem makes clear that evidence, scope, and revision status are already recognized as important components of preference memory; GAPMem does not treat these components, individually, as novel. The distinction pursued here is to make boundary assessment a first-stage constraint on preference formation and to encode relations among preference claims, evidence, contexts, and applicability conditions in a typed graph, so that unsupported generalization can be constrained during both consolidation and retrieval.

Boundary control consequently involves two related but distinct decisions: whether evidence supports writing a preference, and whether a stored preference applies to the current request. The first is a write-time decision about admission and scope formation; the second is a use-time decision about activation or suppression. BenchPreS and OP-Bench primarily expose failures in the second decision, while AdaMem focuses on context-conditioned writing and HabitusMem provides an explicit belief record with scope and status \cite{yoon2026benchpres,hu2026opbench,chen2026adamem,lu2026habitusmem}. GAPMem frames the remaining problem as maintaining a traceable boundary between evidence, preference, and context throughout the memory lifecycle. Under this framing, an unknown scope remains unknown rather than being silently promoted to a global preference; preferences supported in distinct contexts can coexist; and a current explicit request can take precedence over a previously stored preference when the two conflict.

\section{Method}
\label{sec:method}

GAPMem forms preference memory through three stages: dual-source preference inference and consolidation, preference contextualization, and boundary-first graph-constrained control. The first stage extracts explicit preferences from raw conversational context and consolidates implicit preferences from the user's existing memory store. The second stage associates each validated preference with its observed context. The third stage determines evidence-supported applicability boundaries and encodes preferences, evidence, contexts, and boundaries in a graph. For each new request, the system identifies its context and filters candidate preferences according to their boundaries.

\subsection{Dual-Source Preference Inference and Consolidation}

GAPMem uses two separate data paths to form preference memories. Explicit preferences are extracted directly from the user's raw conversational context, including clearly stated preferences, requests, corrections, confirmations, changes, and revocations. Implicit preferences are consolidated from the user's existing memory store. The system analyzes behaviors, choices, experiences, and feedback recorded in existing memory entries to infer tendencies that the user has not stated directly but that are supported by multiple related records. An inferred implicit preference is not represented as something the user explicitly said in a conversation.

Each candidate preference is represented as
\[
p=(c,s,r,v,\tau,\pi,\sigma,o,E),
\]
where $c$, $s$, $r$, and $v$ denote the preference category, subject, relation, and value, respectively; $\tau$ denotes conditions; $\pi$ denotes persistence; $\sigma$ denotes signal type; $o$ denotes the operation; and $E$ denotes a set of evidence items with source information. The relation types are \texttt{PREFERS}, \texttt{AVOIDS}, \texttt{REQUIRES}, and \texttt{PROHIBITS}; the operation is either \texttt{ASSERT} or \texttt{REVOKE}. Categories, subjects, and values use open semantics rather than a closed vocabulary. Each evidence item records its source type, source identifier, and content. Evidence for an explicit preference points to a raw conversation message, whereas evidence for an implicit preference points to an existing memory entry.

For explicit preferences, the system requires at least one direct piece of evidence from a user-authored message and distinguishes persistent preferences from temporary instructions that apply only to the current task. Assistant messages may help resolve context but cannot, by themselves, serve as direct evidence of a user preference. For implicit preferences, the system first retrieves relevant memory entries and then assesses whether the behavior pattern recurs, whether its direction is consistent, and whether task- or context-specific factors offer alternative explanations. A single memory entry is generally insufficient to establish a stable preference. Candidates with insufficient evidence are routed to a pending set rather than added to the stable preference store.

The evidential sufficiency of an implicit preference is defined as
\[
\operatorname{Suff}(p)=
\mathbb{I}\left[
\operatorname{Rep}(E_p)\geq \theta_r
\land
\operatorname{Cons}(E_p)\geq \theta_c
\land
\operatorname{Alt}(E_p)\leq \theta_a
\right],
\]
where $\operatorname{Rep}$ measures repeated support across independent memory records, $\operatorname{Cons}$ measures directional consistency across the evidence, and $\operatorname{Alt}$ measures the strength of alternative explanations, such as task- or context-specific effects. The thresholds $\theta_r$, $\theta_c$, and $\theta_a$ are configurable parameters of the proposed admission rule. The rule specifies an admission policy within the proposed framework. Its numerical calibration and independent effectiveness are outside the scope of the reported retrieval study. If there are too few records to estimate these quantities, the candidate is routed to the pending set.

After candidate generation, the system checks structural validity, source references, evidence content, and atomicity. An independent judge then compares each candidate with the corresponding conversation or memory evidence and checks semantic support, relation accuracy, persistence, condition completeness, and operation accuracy. Only candidates that pass validation and judgment proceed to contextualization and boundary control. Candidates requiring additional context or remaining ambiguous are routed to context expansion or the pending set, respectively. Algorithms~\ref{alg:dual-source-preference} and~\ref{alg:implicit-preference} summarize the explicit and implicit paths. The pseudocode specifies the proposed procedure; the retrieval experiment in Section~\ref{sec:experiments} does not separately validate each formation component.

\begin{algorithm}[!htbp]
\caption{Preference Inference and Evidence Judgment: Explicit Path}
\label{alg:dual-source-preference}
\small
\begin{algorithmic}[1]
\Require User conversation history $H_u$
\Ensure Accepted preferences $P_{\mathrm{accept}}$, pending candidates $Q_{\mathrm{pending}}$, rejected candidates $Q_{\mathrm{reject}}$
\State $P_{\mathrm{accept}},Q_{\mathrm{pending}},Q_{\mathrm{reject}}\gets\emptyset$

\Statex \textbf{Explicit preference path: extraction from raw conversational context}
\State $D\gets\Call{ExtractExplicitSignals}{H_u}$
\ForAll{$d\in D$}
    \State $p\gets\Call{FormAtomicPreference}{d}$
    \State $E_p\gets\Call{LinkDialogueEvidence}{p,H_u}$
    \If{$E_p$ contains no user-authored message supporting $p$}
        \State $Q_{\mathrm{reject}}\gets Q_{\mathrm{reject}}\cup\{p\}$
        \State \textbf{continue}
    \EndIf
    \State $p\gets\Call{AssessRelationConditionPersistenceOperation}{p,H_u}$
    \If{$\neg\Call{ValidateStructureEvidenceAtomicity}{p,E_p}$}
        \State $Q_{\mathrm{reject}}\gets Q_{\mathrm{reject}}\cup\{p\}$
        \State \textbf{continue}
    \EndIf
    \State $j\gets\Call{IndependentJudge}{p,H_u,E_p}$
    \If{$j=\mathrm{ACCEPT}$}
        \State $P_{\mathrm{accept}}\gets P_{\mathrm{accept}}\cup\{p\}$
    \ElsIf{$j=\mathrm{NEED\_CONTEXT}$}
        \State $H_u\gets\Call{ExpandBoundedContext}{H_u}$
        \State Re-extract and re-judge the current candidate batch
    \ElsIf{$j=\mathrm{REVISE}$}
        \State $p\gets\Call{ReviseFromFeedback}{p,j}$
        \State Revalidate and re-judge the revised candidate
    \ElsIf{$j=\mathrm{REJECT}$}
        \State $Q_{\mathrm{reject}}\gets Q_{\mathrm{reject}}\cup\{p\}$
    \Else
        \State $Q_{\mathrm{pending}}\gets Q_{\mathrm{pending}}\cup\{p\}$
    \EndIf
\EndFor
\State \Return $P_{\mathrm{accept}},Q_{\mathrm{pending}},Q_{\mathrm{reject}}$
\end{algorithmic}
\end{algorithm}

\begin{algorithm}[!htbp]
\caption{Preference Inference and Evidence Judgment: Implicit Path}
\label{alg:implicit-preference}
\small
\begin{algorithmic}[1]
\Require Existing memory store $M_u$, thresholds $\theta_r,\theta_c,\theta_a$, and sets $P_{\mathrm{accept}},Q_{\mathrm{pending}},Q_{\mathrm{reject}}$ from Algorithm~\ref{alg:dual-source-preference}
\Ensure Updated $P_{\mathrm{accept}},Q_{\mathrm{pending}},Q_{\mathrm{reject}}$
\Statex \textbf{Implicit preference path: consolidation from the existing memory store}
\State $R\gets\Call{RetrieveRelatedMemoryRecords}{M_u}$
\State $C\gets\Call{GroupRelatedRecords}{R}$
\ForAll{$c\in C$}
    \State $p\gets\Call{InferLatentPreference}{c}$
    \State $E_p\gets\Call{LinkMemoryEvidence}{p,c}$
    \If{$E_p$ is insufficient to assess repetition, consistency, or alternative explanations}
        \State $Q_{\mathrm{pending}}\gets Q_{\mathrm{pending}}\cup\{p\}$
        \State \textbf{continue}
    \EndIf
    \State $r\gets\operatorname{Rep}(E_p)$
    \State $c_s\gets\operatorname{Cons}(E_p)$
    \State $a\gets\operatorname{Alt}(E_p)$
    \If{$r<\theta_r\lor c_s<\theta_c\lor a>\theta_a$}
        \State $Q_{\mathrm{pending}}\gets Q_{\mathrm{pending}}\cup\{p\}$
        \State \textbf{continue}
    \EndIf
    \If{$\neg\Call{CheckInferenceFaithfulness}{p,E_p}$}
        \State $Q_{\mathrm{reject}}\gets Q_{\mathrm{reject}}\cup\{p\}$
        \State \textbf{continue}
    \EndIf
    \State $j\gets\Call{IndependentJudge}{p,M_u,E_p}$
    \If{$j=\mathrm{ACCEPT}$}
        \State $P_{\mathrm{accept}}\gets P_{\mathrm{accept}}\cup\{p\}$
    \ElsIf{$j=\mathrm{REVISE}$}
        \State $p\gets\Call{ReviseFromFeedback}{p,j}$
        \State Revalidate and re-judge the revised candidate
    \ElsIf{$j=\mathrm{REJECT}$}
        \State $Q_{\mathrm{reject}}\gets Q_{\mathrm{reject}}\cup\{p\}$
    \Else
        \State $Q_{\mathrm{pending}}\gets Q_{\mathrm{pending}}\cup\{p\}$
    \EndIf
\EndFor
\State \Return $P_{\mathrm{accept}},Q_{\mathrm{pending}},Q_{\mathrm{reject}}$
\end{algorithmic}
\end{algorithm}

\subsection{Contextualization of Preference Memory}

GAPMem describes the context in which preference evidence occurs using four open-semantic fields:
\[
x=(\text{scenario},\text{topic},\text{object},\text{goal}),
\]
representing the activity or interaction scenario, topic domain, object of the preference, and user's goal. Field values are extracted from the conversation or memory record. A field without supporting evidence is marked as \texttt{UNKNOWN} rather than being filled with a default value.

The context of an explicit preference is extracted from its source conversation and the necessary surrounding messages. The context of an implicit preference is extracted from the memory records supporting the inference. If multiple records support an implicit preference, GAPMem preserves the context of each record and its associated evidence instead of merging them into a vague summary. This representation distinguishes the context in which a preference was observed from the conditions under which it applies. The former does not automatically imply the latter.

For each new request, GAPMem constructs a context representation using the same four fields. It compares the request context with the observed contexts associated with candidate preferences. The resulting field-level matches provide evidence for boundary assessment but do not, by themselves, establish applicability. Algorithm~\ref{alg:contextualization} describes context construction.

\begin{algorithm}[!htbp]
\caption{Preference Context Construction and Request Context Identification}
\label{alg:contextualization}
\small
\begin{algorithmic}[1]
\Require Accepted preferences $P_{\mathrm{accept}}$, conversation history $H_u$, memory store $M_u$, current request $q$
\Ensure Observed-context mapping $C_p$, request context $x_q$, field-level matching results $\mathrm{Match}$
\State $C_p\gets\emptyset$
\ForAll{$p\in P_{\mathrm{accept}}$}
    \If{$p$ is explicit}
        \State $E_p\gets\Call{GetDialogueEvidenceAndContext}{p,H_u}$
    \Else
        \State $E_p\gets\Call{GetMemoryEvidence}{p,M_u}$
    \EndIf
    \ForAll{$e\in E_p$}
        \State $x_e\gets\Call{ExtractFourDimensionalContext}{e}$
        \ForAll{field $d\in x_e$}
            \If{$d$ is unsupported by evidence}
                \State $d\gets\mathrm{UNKNOWN}$
            \EndIf
        \EndFor
        \State $C_p\gets C_p\cup\{(x_e,e)\}$
        \Comment{Preserve the association between context and source evidence}
    \EndFor
\EndFor
\State $x_q\gets\Call{ExtractFourDimensionalContext}{q}$
\ForAll{field $d\in x_q$}
    \If{$d$ is unsupported by evidence}
        \State $d\gets\mathrm{UNKNOWN}$
    \EndIf
\EndFor
\ForAll{$p\in P_{\mathrm{accept}}$}
    \State $\mathrm{Match}[p]\gets\Call{CompareContextFields}{x_q,C_p}$
    \Comment{Return matched, unmatched, and unknown fields; do not infer applicability here}
\EndFor
\State \Return $C_p,x_q,\mathrm{Match}$
\end{algorithmic}
\end{algorithm}

\subsection{Boundary-First Graph-Constrained Control}

GAPMem represents user preferences as a typed graph $G_u=(V_u,E_u)$. Nodes include preference, evidence, observed-context, and request-context nodes. Typed edges include \texttt{SUPPORTED\_BY}, \texttt{OBSERVED\_IN}, \texttt{APPLIES\_UNDER}, \texttt{EXCLUDED\_UNDER}, \texttt{CONTRADICTS}, and \texttt{SUPERSEDES}. The \texttt{SUPPORTED\_BY} edge links a preference to its supporting evidence; \texttt{OBSERVED\_IN} links it to the context in which the evidence occurred; and \texttt{APPLIES\_UNDER} and \texttt{EXCLUDED\_UNDER} encode applicability and exclusion conditions.

Boundary assessment takes place before a preference is added to the stable graph. Based on explicit user statements and supporting evidence, GAPMem determines whether the preference is globally applicable, locally applicable, excluded in a particular context, or of unknown scope. Only evidence-supported boundaries are encoded as graph relations. If the scope is unknown, the system does not add a global applicability edge. Preferences supported in different contexts are retained with their respective boundaries. Preferences that conflict within overlapping scopes are linked with a conflict relation. A supersession relation is added only when user evidence indicates that a newer preference updates or replaces an earlier one.

At request time, GAPMem first identifies the request context, retrieves semantically related preferences, and then applies boundary constraints. Preferences matching an \texttt{EXCLUDED\_UNDER} condition are removed from the candidate set. Preferences with unknown boundaries or unresolved conflicts are assigned to an uncertain set. Only preferences with matching \texttt{APPLIES\_UNDER} conditions or explicit evidence of global applicability proceed to ranking. Ranking scores cannot override explicit exclusion relations. If a current request contains an explicit instruction that conflicts with a historical preference, the current instruction takes precedence. Algorithm~\ref{alg:boundary-control} describes graph construction and preference activation.

\begin{algorithm}[!htbp]
\caption{Boundary-First Graph Writing and Preference Activation}
\label{alg:boundary-control}
\small
\begin{algorithmic}[1]
\Require Accepted preferences $P_{\mathrm{accept}}$, observed-context mapping $C_p$, preference graph $G_u$, current request $q$
\Ensure Updated graph $G_u$, active preferences $P_{\mathrm{active}}$, uncertain preferences $P_{\mathrm{uncertain}}$

\Statex \textbf{Write phase: assess boundaries before adding graph relations}
\ForAll{$p\in P_{\mathrm{accept}}$}
    \State $B_p\gets\Call{InferEvidenceSupportedBoundary}{p,C_p}$
    \If{$B_p$ is unsupported by evidence}
        \State $\Call{RouteToPending}{p}$
        \State \textbf{continue}
    \EndIf
    \State Create or update preference node $P_p$ in $G_u$
    \State Create evidence nodes $E_p$ and observed-context nodes $C_p$
    \State Add $\mathrm{SUPPORTED\_BY}(P_p,E_p)$
    \State Add $\mathrm{OBSERVED\_IN}(P_p,C_p)$
    \If{$B_p$ specifies evidence-supported applicability conditions}
        \State Add $\mathrm{APPLIES\_UNDER}(P_p,B_p)$
    \EndIf
    \If{$B_p$ specifies evidence-supported exclusion conditions}
        \State Add $\mathrm{EXCLUDED\_UNDER}(P_p,B_p)$
    \EndIf
    \If{$B_p$ is unknown}
        \State Mark the boundary of $p$ as $\mathrm{UNKNOWN}$
        \State Do not add a global applicability edge
    \EndIf
    \State $\Call{LinkConflictsAndUpdates}{P_p,G_u}$
\EndFor

\Statex \textbf{Activation phase: filter by boundaries before ranking}
\State $x_q\gets\Call{ExtractFourDimensionalContext}{q}$
\State $P_{\mathrm{cand}}\gets\Call{RetrieveRelatedPreferences}{G_u,q}$
\State $P_{\mathrm{active}},P_{\mathrm{uncertain}}\gets\emptyset$
\ForAll{$p\in P_{\mathrm{cand}}$}
    \If{$p$ is revoked or superseded by a valid \texttt{SUPERSEDES} relation}
        \State \textbf{continue}
    \EndIf
    \If{$x_q$ satisfies an \texttt{EXCLUDED\_UNDER} condition of $p$}
        \State \textbf{continue}
    \EndIf
    \If{the boundary of $p$ is $\mathrm{UNKNOWN}$ or a relevant conflict is unresolved}
        \State $P_{\mathrm{uncertain}}\gets P_{\mathrm{uncertain}}\cup\{p\}$
        \State \textbf{continue}
    \EndIf
    \If{$x_q$ satisfies an \texttt{APPLIES\_UNDER} condition of $p$}
        \State $P_{\mathrm{active}}\gets P_{\mathrm{active}}\cup\{p\}$
    \ElsIf{$p$ has explicit evidence of global applicability}
        \State $P_{\mathrm{active}}\gets P_{\mathrm{active}}\cup\{p\}$
    \EndIf
\EndFor
\State $P_{\mathrm{active}}\gets\Call{RankWithinBoundary}{P_{\mathrm{active}},q}$
\If{$q$ contains an explicit user instruction that conflicts with a historical preference}
    \State Apply the current instruction and suppress the conflicting historical preference
\EndIf
\State \Return $G_u,P_{\mathrm{active}},P_{\mathrm{uncertain}}$
\end{algorithmic}
\end{algorithm}

\FloatBarrier
\section{Experiments}
\label{sec:experiments}

\subsection{Research Questions}

The experiments compare a full-history baseline with four preference-retrieval configurations. We address the following research questions:

\begin{itemize}
    \item \textbf{RQ1:} How do the five configurations differ in preference precision, recall, and F1?
    \item \textbf{RQ2:} How does combining raw memory with scenario-aware retrieval affect preference matching compared with raw memory alone?
    \item \textbf{RQ3:} How do the retrieval configurations differ in strict checklist coverage, contradiction rate, and scene-contamination rate?
\end{itemize}

\subsection{Evaluation Data and Protocol}

The evaluation is an exploratory case study of preference retrieval on three CUPID cases. It does not constitute a full CUPID benchmark reproduction. We evaluate preference retrieval using preference precision, recall, and F1, together with checklist-based diagnostics. The raw-memory condition uses the \texttt{evidence} field in the preference pipeline's intermediate outputs rather than \texttt{data.answer}. The raw-memory-plus-scenario-aware condition combines preference-relevant evidence retrieved from the raw memory store with preferences retrieved for the recognized scenario.

\paragraph{Models.}
The base LLM is \texttt{qwen3.6-plus}, and the evaluation judge is \texttt{qwen3.7}. These names identify the model aliases used in the study. Evaluation judgments are model-based, and the inferred implicit preferences have not been independently validated by human annotators.

Each case uses an independent memory-store identifier. Evidence-based and scenario-aware retrieval use the same eligible memory snapshot for each case. The study evaluates preference inference and retrieval. Final user-task responses were not generated or scored.

Precision, recall, and F1 are micro-averaged over scored samples. Checklist indicators are macro-averaged. Unscored instances and failed calls are not counted as zero. Checklist diagnostics were available for all three cases in the evidence-based condition. Preference-matching scores were available for only two cases because one matcher entry did not correspond to the requested checklist. The unmatched case is excluded from that condition's precision, recall, and F1 calculation. The complete-pair analysis uses the same two cases for all four retrieval configurations.

\paragraph{Scope of the comparison.}
The five configurations compare retrieval behavior. They do not isolate the causal contribution of boundary-first admission, individual graph relations, or the implicit-preference sufficiency thresholds. Final response quality, runtime, and token cost were not evaluated. The zero contradiction and scene-contamination rates reported below describe this small case set and do not demonstrate a reduction in either error type.

\paragraph{Reproducibility limitations.}
The paper documents the model aliases, memory-store isolation, scoring availability, and aggregate outcomes. The complete case manifest and selection record, prompts, retrieval and decoding configurations, numerical admission settings, dated model snapshots, and per-case execution traces are not included. These omissions prevent exact independent reproduction from this paper alone. The results are therefore presented as descriptive observations from a limited case study, with no claim of representative benchmark performance or independently reproducible validation of the complete framework.

\subsection{Compared Configurations}

We compare five configurations: one full-history baseline and four retrieval configurations.

\begin{itemize}
    \item \textbf{Base LLM:} the base language model receives the complete history.
    \item \textbf{Raw memory:} preference-relevant evidence is retrieved from the raw memory store.
    \item \textbf{Raw memory + scenario-aware retrieval:} raw memory is combined with scenario-aware retrieval.
    \item \textbf{Evidence-based preference retrieval:} preferences are retrieved using evidence-based matching.
    \item \textbf{Scenario-aware preference retrieval:} the current scenario is identified and used to retrieve relevant preferences.
\end{itemize}

\subsection{Metrics}

We report precision, recall, and F1 for preference matching. We also report strict checklist coverage, contradiction rate, and scene-contamination rate. Strict coverage requires full support for a checklist item. The contradiction rate measures retrieved preferences that conflict with the evaluation checklist, while the scene-contamination rate measures preferences retrieved from an irrelevant scenario.

The Base LLM full-history baseline was evaluated for precision, recall, and F1. Checklist diagnostics were not reported for this baseline; therefore, it is not included in the strict-coverage comparison.

\subsection{Results}

\begin{figure*}[t]
\centering
\includegraphics[width=\textwidth]{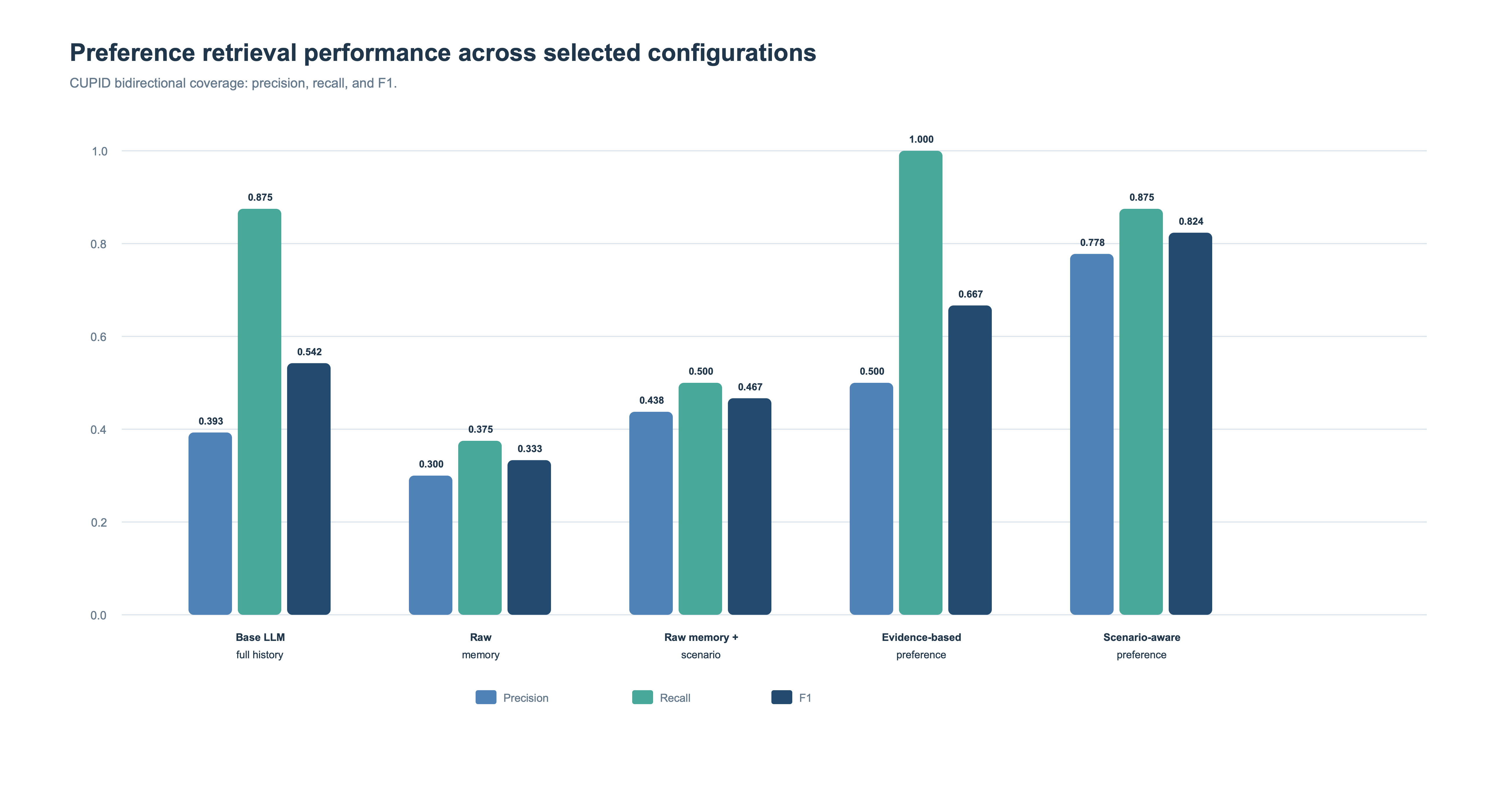}
\caption{Precision, recall, and F1 across the five configurations.
Evidence-based preference retrieval is scored on two cases; the other configurations are scored on three.
The complete-pair results in Table~\ref{tab:paired-results} use the same two cases for all four retrieval configurations.
The two raw-memory configurations are shown next to each other.}
\label{fig:retrieval-f1}
\end{figure*}

\paragraph{Preference retrieval performance.}
Figure~\ref{fig:retrieval-f1} reports precision, recall, and F1 for the five configurations. The Base LLM full-history baseline achieved precision of 0.3929, recall of 0.8750, and F1 of 0.5423. Raw memory achieved an F1 of 0.3333. Combining raw memory with scenario-aware retrieval increased F1 to 0.4667. Among the two preference-specific retrieval configurations, scenario-aware retrieval achieved an F1 of 0.8235, while evidence-based retrieval achieved an F1 of 0.6667 on the two cases for which F1 was available. Evidence-based retrieval had perfect recall on its scored cases, whereas scenario-aware retrieval showed a more balanced precision-recall profile across all three cases.

\paragraph{Checklist coverage and retrieval diagnostics.}
Evidence-based preference retrieval achieved strict checklist coverage of 1.0000, followed by scenario-aware retrieval at 0.8889. Raw memory plus scenario-aware retrieval achieved 0.5000, compared with 0.3333 for raw memory alone. The contradiction and scene-contamination rates were both 0.0000 for all four retrieval configurations. Table~\ref{tab:retrieval-diagnostics} reports the diagnostic results.

\begin{table*}[t]
\centering
\caption{Checklist coverage and retrieval diagnostics for the four retrieval configurations.}
\label{tab:retrieval-diagnostics}
\small
\setlength{\tabcolsep}{4pt}
\begin{tabular}{@{}lcccc@{}}
\toprule
Method & \shortstack{Diagnostic\\scored/planned} & \shortstack{Strict\\coverage} & \shortstack{Contradiction\\rate} & \shortstack{Scene-contamination\\rate} \\
\midrule
Raw memory & 3/3 & 0.3333 & 0.0000 & 0.0000 \\
Raw memory + scenario-aware retrieval & 3/3 & 0.5000 & 0.0000 & 0.0000 \\
Evidence-based preference retrieval & 3/3 & 1.0000 & 0.0000 & 0.0000 \\
Scenario-aware preference retrieval & 3/3 & 0.8889 & 0.0000 & 0.0000 \\
\bottomrule
\end{tabular}

\vspace{2pt}
\begin{minipage}{0.95\textwidth}
\footnotesize
Checklist indicators are macro-averaged. Strict coverage requires full
support for a checklist item. Diagnostic scoring was completed for all
three cases in each retrieval configuration.
\end{minipage}
\end{table*}

\paragraph{Complete-pair comparison.}
We also compared the four retrieval configurations on the two cases that were successfully scored by all configurations. Scenario-aware preference retrieval achieved the highest paired F1 (0.8163), followed by evidence-based retrieval (0.6667), raw memory plus scenario-aware retrieval (0.2000), and raw memory (0.0000). Paired strict coverage was 0.8333 for scenario-aware retrieval, 1.0000 for evidence-based retrieval, 0.2500 for raw memory plus scenario-aware retrieval, and 0.0000 for raw memory. Table~\ref{tab:paired-results} reports these complete-pair results.

\begin{table*}[t]
\centering
\caption{Complete-pair comparison on the two cases scored by all four retrieval configurations.}
\label{tab:paired-results}
\small
\begin{tabular}{lccc}
\toprule
Method & Paired strict coverage & Paired F1 & F1 difference vs. raw memory \\
\midrule
Raw memory & 0.0000 & 0.0000 & 0.0000 \\
Raw memory + scenario-aware retrieval & 0.2500 & 0.2000 & 0.2000 \\
Evidence-based preference retrieval & 1.0000 & 0.6667 & 0.6667 \\
Scenario-aware preference retrieval & 0.8333 & 0.8163 & 0.8163 \\
\bottomrule
\end{tabular}

\vspace{2pt}
\begin{minipage}{0.95\textwidth}
\footnotesize
Paired statistics are computed on the same two cases for every retrieval
configuration. The F1 difference is calculated relative to raw memory.
\end{minipage}
\end{table*}

\paragraph{Interpretation.}
In this preliminary evaluation, scenario-aware preference retrieval achieved the highest F1 among the configurations with F1 scores available for all three cases and the highest F1 in the complete-pair comparison. Evidence-based retrieval achieved the highest strict checklist coverage and perfect recall on its scored cases, although its F1 was available for only two cases. Combining raw memory with scenario-aware retrieval improved overall F1 and strict coverage over raw memory alone, but its scores remained below those of the two preference-specific retrieval configurations.

These results are descriptive and should be interpreted in light of the small evaluation set: three cases overall and two cases in the complete-pair comparison. The evaluation measures preference retrieval and checklist diagnostics rather than final response quality. The results therefore provide preliminary evidence for further testing with more cases, human-validated preference labels, and response-level measures.

\section{Discussion}

The preliminary evaluation shows different retrieval behavior across the selected configurations. Scenario-aware retrieval achieved an F1 of 0.8235 across three cases, while evidence-based retrieval achieved an F1 of 0.6667 on its two scored cases. Raw memory achieved an F1 of 0.3333, and adding scenario-aware retrieval reached 0.4667. These observations motivate studying evidence-linked and context-sensitive preference retrieval, but they do not identify which part of GAPMem causes the observed differences. In particular, the experiment does not compare graph-constrained memory with an otherwise equivalent flat representation or isolate boundary-first admission. The lower score for the raw-plus-scenario configuration relative to preference-specific retrieval motivates further investigation of how the retrieved evidence and preferences are combined.

The evidence is limited by the three-case study, the two-case complete-pair comparison, model-generated implicit preferences without independent human validation, and the incomplete reproducibility record described in Section~\ref{sec:experiments}. The absence of observed contradictions or scene contamination in this small set does not establish that GAPMem prevents either error. The retrieval results also provide no direct measure of final response quality or efficiency. Broader case coverage, human-validated labels, and controlled comparisons of admission rules and graph representations would be required to test those claims.

\section{Conclusion}

GAPMem provides a framework for separating preference evidence, observed context, and supported applicability. It combines explicit and implicit preference-formation paths with typed graph relations and boundary-constrained activation.

In an exploratory study on three CUPID cases, scenario-aware preference retrieval achieved an F1 of 0.8235. Evidence-based retrieval achieved strict checklist coverage of 1.0000 across three cases and an F1 of 0.6667 on its two scored cases. Adding scenario-aware retrieval to raw memory increased F1 from 0.3333 to 0.4667. These case-specific observations motivate further investigation of structured preference retrieval.

The present evidence does not establish general benchmark superiority, the independent effectiveness of graph constraints or boundary-first admission, or improvements in response quality and efficiency. The small case set, model-based judgments, and limited reproducibility define the scope of this study.

\bibliographystyle{unsrt}  
\bibliography{references}  

\end{document}